\documentclass[runningheads]{llncs}
\usepackage[T1]{fontenc}
\usepackage{newtxtext}
\usepackage{amsmath}
\usepackage[varvw]{newtxmath}
\usepackage{booktabs}
\usepackage{tikz}
\usepackage{pgfplots}
\pgfplotsset{compat=1.16}
\usepackage{algorithm}
\usepackage{algpseudocode}
\usetikzlibrary{positioning,arrows.meta,fit,shapes.geometric}
\usepackage[colorlinks=true,linkcolor=blue,citecolor=blue,urlcolor=blue]{hyperref}
\begin{document}

\title{Retail Merchandise Planning using Reinforcement Learning}
\titlerunning{Retail Merchandise Planning using RL}

\author{Ankur Verma\inst{1} \and
Namrata Gupta\inst{2} \and
Siddharth Shahi\inst{3} \and
Ankit Raj\inst{4} \and
Vasu Bhanderi\inst{5} \and
Vishnu Bhanderi\inst{6} \and
Ankit Solanki\inst{7} \and
Sharad LM\inst{8}}
\authorrunning{A. Verma et al.}
\institute{TrueGradient AI\\
${}^{1}$\email{ankur@truegradient.ai}, ${}^{2}$\email{namrata@truegradient.ai}, ${}^{3}$\email{sid@truegradient.ai}, ${}^{4}$\email{ankit@truegradient.ai}, ${}^{5}$\email{vasu@truegradient.ai}, ${}^{6}$\email{vishnu@truegradient.ai}, ${}^{7}$\email{ankitsolanki@truegradient.ai}, ${}^{8}$\email{sharad@truegradient.ai}}

\maketitle

\begin{abstract}
Retail planning often treats demand forecasting, inventory, and pricing in silos, even though decisions in one function affect outcomes in the others. We present an integrated planning framework that connects these functions in a single decision system. Each function keeps its own model but exposes a small set of sanctioned, probabilistic actions. Neural network demand models and Operations Research simulations form a probabilistic world model of how planning choices may affect business outcomes. A Reinforcement Learning agent uses this model to evaluate interconnected decisions over time, accounting for uncertainty and cross-functional effects, for example, how a price change can shift demand and alter inventory requirements. Rather than optimizing each function in isolation, the agent selects actions against a shared north-star objective and operational constraints. On a live retail deployment, the agent outperforms siloed planning on every objective tested, raising fill rate, in-stock availability and margin, and its advantage persists when the world model is deliberately misspecified. The framework provides a path from probabilistic forecasts and simulations to coordinated planning decisions.

\end{abstract}

\section{Introduction}

A retail plan is a bundle of decisions made by different teams on different clocks. Demand planners publish a forecast. Merchandisers set prices, promotions and markdowns. Supply planners set safety stock and place orders against the forecast they were handed. Each team optimises its own key performance indicator and treats the others' decisions as fixed inputs. The forecast, however, is not an input to the business: it is an \emph{output} of the very price decisions it is supposed to inform, and inventory availability in turn censors the demand that the next forecast learns from.

\paragraph{The failure mode.}
Siloed planning produces three recurring pathologies. (i)~\emph{Uncoordinated stimulus}: a price cut or promotion is launched against a forecast that does not contain it, so the lift arrives without stock and becomes lost sales, while the forecast later learns the wrong lesson from censored demand. (ii)~\emph{Stranded inventory}: supply buys to a forecast that pricing then contradicts, for example by holding full price on a slowing item, so working capital is locked and recovered only through deeper, later markdowns. (iii)~\emph{Sequential sub-optimality}: even when hand-offs are clean, optimising forecast accuracy, then margin, then service level, one after another, reaches a plan that no single function would change but that the business as a whole could improve. These effects are largest in short, seasonal, event-driven windows, exactly where most of a retailer's margin is earned.

\paragraph{Evidence from live data.}
The pathologies are not hypothetical. In the apparel deployment studied here (Table~\ref{tab:evidence}), the markdown engine deepens price cuts on $60\%$ of stocked styles, a quarter of which hold less than four weeks of forecast demand, while the retailer's own calendar rule and the engine disagree by more than ten points of depth on $60\%$ of styles. Sitewide coupons stacked on top take $13\%$ of styles below unit cost in a holiday week. Each function is locally rational; together they discount stock that would sell anyway and leave excess stock untouched.

\paragraph{A single decision system.}
We propose to replace the chain of hand-offs with one decision-maker that sees all three levers at once, without replacing the engines that encode years of domain logic. Each engine publishes a set of \emph{sanctioned} options from its own model: forecast quantiles and an offset, approved markdown moves, and allowed service levels. A \emph{probabilistic world model}, combining neural demand models with Operations Research (OR) simulations of lead times, receipts, stock-outs and markdowns, values every combination of options under uncertainty. A \emph{reinforcement-learning (RL) agent} then selects plans against a shared north-star objective and returns a probability distribution over them rather than a single verdict.

\paragraph{Contributions.}
(1)~An RL formulation of merchandise planning with a joint action, a learned world model of demand, price and inventory, and siloed planning as a restricted policy (Sect.~\ref{sec:problem}). (2)~Action sets derived from each engine's own science (Sect.~\ref{sec:agents}). (3)~A risk-sensitive north-star reward and a Boltzmann policy that recommends a distribution over plans (Sect.~\ref{sec:policy}). (4)~A business-oriented evaluation on a live apparel deployment against both the retailer's markdown engine and its business-rule cadence (Sect.~\ref{sec:exp}).

\section{Related Work}

Sales and operations planning aligns commercial and supply decisions procedurally~\cite{ref_snop}. Operations research has long shown that pricing and inventory should be decided together, for a finite stock over a season~\cite{ref_gallego} and under replenishment~\cite{ref_federgruen}, and the newsvendor critical ratio links the cost of a lost sale to the cost of an unsold unit~\cite{ref_silver}. Our forecasting engine follows the deep-learning architecture of~\cite{ref_nlp}. Reinforcement learning~\cite{ref_sutton} learns decisions from reward. Model-based RL, from Dyna~\cite{ref_dyna} to world-model methods~\cite{ref_mbpo}, plans in a learned simulator, suiting domains where real interaction is costly. Probabilistic graphical models~\cite{ref_pgm} justify reusing demand simulations across actions, and CVaR~\cite{ref_cvar} supplies the risk measure. Deep RL has been applied to inventory control in isolation~\cite{ref_gijsbrechts}; we are not aware of work that applies it jointly to forecasting, pricing and inventory through the action sets of deployed engines.

\section{Reinforcement Learning Formulation}
\label{sec:problem}

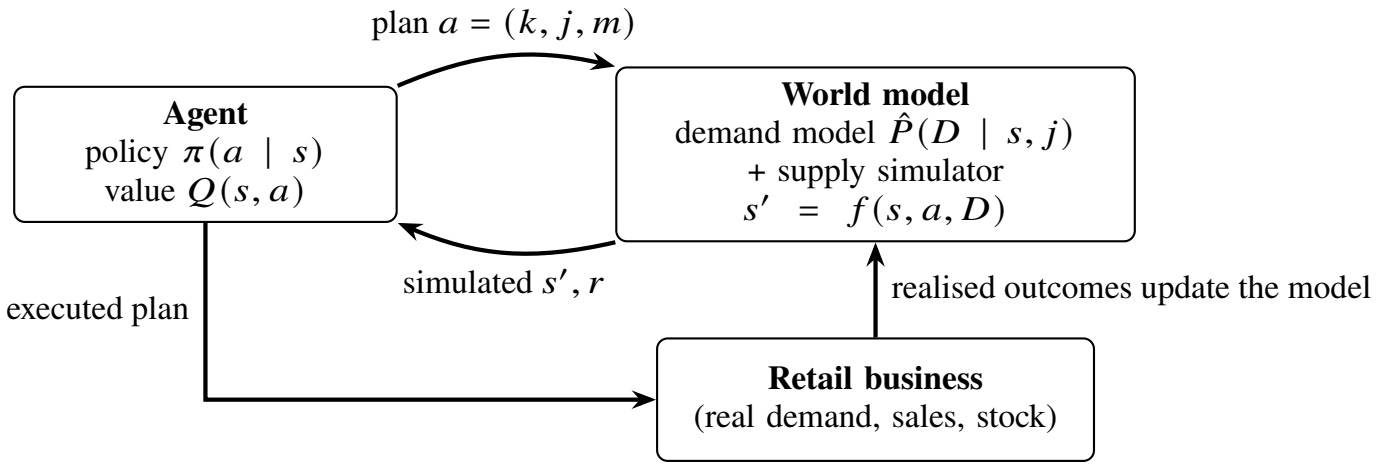
\begin{figure}[t]
\centering
\begin{tikzpicture}[scale=0.9,transform shape,font=\scriptsize,node distance=4mm,
 box/.style={draw,rounded corners=2pt,align=center,inner sep=3pt,minimum height=9mm},
 arr/.style={-{Stealth[length=1.6mm]},thick}]
\node[box,text width=26mm] (ag) {\textbf{Agent}\\policy $\pi(a\mid s)$\\value $Q(s,a)$};
\node[box,text width=36mm,right=16mm of ag] (wm) {\textbf{World model}\\demand model $\hat P(D\mid s,j)$\\+ supply simulator $s'=f(s,a,D)$};
\node[box,text width=30mm,below=7mm of wm] (env) {\textbf{Retail business}\\(real demand, sales, stock)};
\draw[arr] (ag.north east) to[bend left=18] node[above]{plan $a=(k,j,m)$} (wm.north west);
\draw[arr] (wm.south west) to[bend left=18] node[below]{simulated $s',r$} (ag.south east);
\draw[arr] (ag.south) |- node[pos=0.25,left]{executed plan} (env.west);
\draw[arr] (env.north) -- node[right]{realised outcomes update the model} (wm.south);
\end{tikzpicture}
\caption{Model-based RL loop: plan in the world model, act in the business, update the model from what happens.}
\label{fig:loop}
\end{figure}

An agent repeatedly chooses a plan, observes the business's response and improves. As live experiments are slow and costly, it plans inside a \emph{world model} built from the demand and supply engines, corrected by reality every cycle (Fig.~\ref{fig:loop}).

\subsection{The Planning MDP}

We model each series $i$ (an item at a stocking or selling node) as a Markov decision process $\langle\mathcal S,\mathcal A,P,r,\gamma\rangle$ over periods $t=1,\dots,T$.

\paragraph{State.} $s_t$: base forecast $\hat y_{t:T}$ and its historical error, stock $I_t$, inbound pipeline, lead time $L$, reorder cycle $R$, price, unit cost, elasticity $\varepsilon$ and forecast trust zone.

\paragraph{Action.} One action is a joint plan across the three functions,
\begin{equation}
a=(k,j,m)\in\mathcal A(s)\subseteq\mathcal A_F\times\mathcal A_P(s)\times\mathcal A_S(s),
\label{eq:joint}
\end{equation}
where $k$ is a forecast commitment, $j$ a price or markdown move and $m$ a safety-stock policy. Each set comes from its own engine, \eqref{eq:ladder}, \eqref{eq:corridor} and \eqref{eq:ssgrid} in Sect.~\ref{sec:agents}, so its size is series-specific.

\paragraph{Transition.} In a period, demand is realised, sales are served from available stock, and stock is updated with sales and arrivals $A_t$:
\begin{equation}
D_t\sim P(\cdot\mid s_t,j),\quad S_t=\min(D_t,I_t+A_t),\quad I_{t+1}=I_t+A_t-S_t,
\label{eq:trans}
\end{equation}
where orders placed now arrive after the lead time, so today's action shapes tomorrow's state.

\paragraph{Reward.} The business chooses a \emph{north star}, a weight vector $w$ over business scores $\phi_c\in[0,1]$ (fill rate, in-stock, sell-through, forecast accuracy, working capital, margin; Table~\ref{tab:ns}):
\begin{equation}
r_t=\sum_c w_c\,\phi_c(s_t,a,s_{t+1}).
\label{eq:reward}
\end{equation}

\paragraph{Objective.} The agent seeks a policy $\pi(a\mid s)$ that maximises the expected sum of rewards \eqref{eq:reward}, and the value of an action is its action-value $Q$:
\begin{equation}
J(\pi)=\mathbb E_\pi\Bigl[\sum_{t=1}^{T}\gamma^{t-1}r_t\Bigr],\qquad Q^\pi(s,a)=\mathbb E\Bigl[\sum_{h=0}^{H-1}\gamma^{h}r_{t+h}\Bigm|s_t=s,\,a_t=a\Bigr].
\label{eq:return}
\end{equation}
The optimal action-value satisfies the Bellman equation $Q^\star(s,a)=\mathbb E\bigl[r+\gamma\max_{a'}Q^\star(s',a')\bigr]$~\cite{ref_sutton}.

\subsection{The World Model: Demand, Price and Inventory}

The world model, the agent's learned estimate $\hat P$ of \eqref{eq:trans}, has one part per function; only demand is random.

\paragraph{Demand.}
The neural forecasting stack gives a base forecast $\hat y_t$. The world model corrects it for the forecast's own track record and adds uncertainty of the size the forecast has actually shown:
\begin{equation}
D_t=(1+b)\,\hat y_t\,g_t(c_j)\,\xi_t,\qquad b=\frac{n\,\hat b+n_0\,\bar b}{n+n_0},\qquad\mathbb E[\xi_t]=1,\;\mathrm{CV}(\xi_t)=\sigma.
\label{eq:demand}
\end{equation}
Here $\hat b$ is the series' mean relative error of its locked forecasts over $n$ months, $\bar b$ the portfolio average and $n_0=6$, so a series with little history is trusted to have the portfolio's bias rather than its own noisy estimate. The shock $\xi_t$ is Gamma-distributed, right-skewed like real demand, with coefficient of variation $\sigma$ equal to the series' historical relative error.

\paragraph{Price.}
A price move $c_j$ from the pricing engine's set is live for a promotional window of $W$ periods. It changes the selling price and, through the elasticity $\varepsilon$, the demand multiplier $g_t$ in \eqref{eq:demand}:
\begin{equation}
p_t=p_0\bigl(1+c_j\,\mathbb 1[t\le W]\bigr),\qquad g_t(c_j)=\max\bigl(0,\,1+\varepsilon\,c_j\,\mathbb 1[t\le W]\bigr).
\label{eq:price}
\end{equation}
A cut raises units but lowers the margin per unit. The period's margin, net of the cost of carrying stock, is
\begin{equation}
\mathrm{GM}_t=(p_t-\kappa)\,S_t-h\,\kappa\,I_{t+1},
\label{eq:margin}
\end{equation}
with $p_t$ from \eqref{eq:price}, $\kappa$ the unit cost and $h$ the holding-cost rate per period. The units-versus-margin trade-off is thus inside the reward.

\paragraph{Inventory.}
Stock evolves by \eqref{eq:trans}. An order $O_t$ placed in period $t$ arrives $L$ periods later, and the order decision looks at the inventory position, stock on hand plus everything already on order:
\begin{equation}
A_t=O_{t-L},\qquad IP_t=I_t+\sum_{\tau=t-L+1}^{t-1}O_\tau,\qquad \mathrm{LS}_t=D_t-S_t.
\label{eq:inventory}
\end{equation}
The order rule of Sect.~\ref{sec:inv} sets $O_t$ from $IP_t$, the committed forecast $f^{(k,j)}$ and the safety-stock policy $m$. Unserved demand $\mathrm{LS}_t$ is lost. This is how the three choices meet: the price changes $D_t$, the forecast commitment changes how much is ordered, the safety stock changes when, and the lead time decides whether the order arrives in time to serve the demand the price created.

Only the price $j$ changes demand, so demand is conditionally independent of $(k,m)$ given price~\cite{ref_pgm}: one set of simulated demand paths per price evaluates every commitment and buffer, on identical paths.

\subsection{Model-Based Value Estimation}

For each candidate plan, the agent rolls the world model forward $M$ times over the planning horizon and averages the returns. Because a merchant cares about bad outcomes as well as average ones, the value is risk-adjusted with the conditional value-at-risk~\cite{ref_cvar} of the worst $\alpha$ share of rollout returns $G$:
\begin{equation}
\widehat Q_w(s,a)=\bar G(a)-\lambda\bigl(\bar G(a)-\mathrm{CVaR}_\alpha[G(a)]\bigr),\qquad\bar G(a)=\frac1M\sum_{n=1}^{M}\sum_{h=0}^{H-1}\gamma^h r^{(n)}_h(a),
\label{eq:obj}
\end{equation}
where $\bar G$ is the sample estimate of $Q^\pi$ in \eqref{eq:return}. This is model-based RL in the Dyna tradition~\cite{ref_dyna,ref_mbpo}: the agent improves its decisions with simulated experience and corrects the simulator with real experience.

\subsection{Policy}

Values become a softmax (Boltzmann) policy over admissible plans:
\begin{equation}
\pi(a\mid s)=\frac{\exp\{\widehat Q_w(s,a)/\tau\}}{\sum_{a'\in\mathcal A(s)}\exp\{\widehat Q_w(s,a')/\tau\}},\qquad a^\star=\arg\max_{a\in\mathcal A(s)}\widehat Q_w(s,a).
\label{eq:policy}
\end{equation}
The temperature $\tau$ sets how sharply the policy prefers the best plan; $a^\star$ is executed, and the distribution shows planners how many plans are nearly as good. It can be read one function at a time:
\begin{equation}
\pi(k,j,m\mid s)=\pi(j\mid s)\;\pi(k\mid j,s)\;\pi(m\mid k,j,s),
\label{eq:chain}
\end{equation}
that is, a price recommendation, the forecast to commit given that price, and the buffer given both. Business rules restrict $\mathcal A(s)$ directly; trust gating (Sect.~\ref{sec:policy}) removes extreme forecast commitments where the forecast is unreliable.

Rollouts span the lead time, the agent re-plans every cycle, and realised outcomes update $b$, $\sigma$ and $\varepsilon$.

\subsection{Siloed Planning as a Restricted Policy}

Today each function maximises its own reward (accuracy, revenue--margin, service level), so the siloed policy is a product of independent choices,
\begin{equation}
\pi_{\mathrm{silo}}(k,j,m\mid s)=\pi_F(k\mid s)\;\pi_P(j\mid s)\;\pi_S(m\mid s),
\label{eq:silo}
\end{equation}
ignoring that the right forecast depends on the price and the right buffer on both. Choosing against the shared reward instead yields the \emph{value of coordination}
\begin{equation}
\mathrm{VoC}_w=\mathbb E_s\bigl[Q_w(s,a^\star)-Q_w(s,a_{\mathrm{silo}})\bigr]\;\ge\;0,
\label{eq:voc}
\end{equation}
which is non-negative whenever the siloed plan lies in $\mathcal A(s)$.

\section{Functional Agents as Action Generators}
\label{sec:agents}

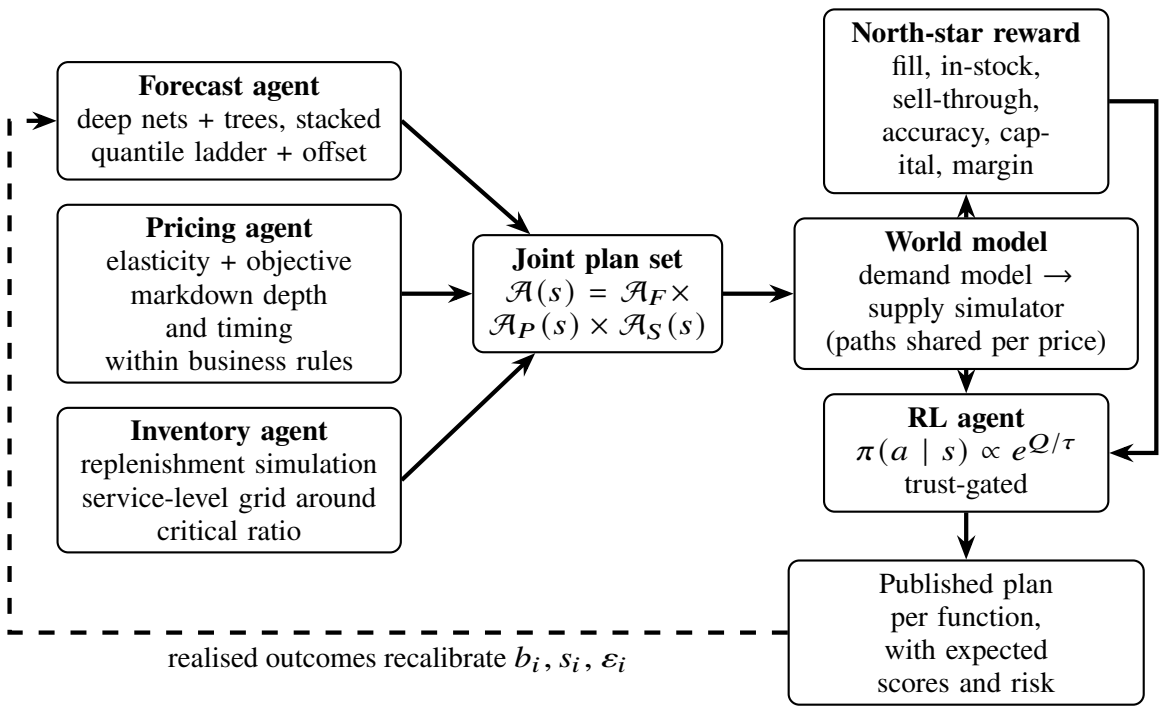
\begin{figure}[!htb]
\centering
\begin{tikzpicture}[scale=0.78,transform shape,font=\scriptsize,node distance=2mm,
 box/.style={draw,rounded corners=2pt,align=center,inner sep=3pt,minimum height=8mm},
 arr/.style={-{Stealth[length=1.6mm]},thick}]
\node[box,text width=27mm] (F) {\textbf{Forecast agent}\\deep nets + trees, stacked\\quantile ladder + offset};
\node[box,text width=27mm,below=of F] (P) {\textbf{Pricing agent}\\elasticity + objective\\markdown depth and timing\\within business rules};
\node[box,text width=27mm,below=of P] (S) {\textbf{Inventory agent}\\replenishment simulation\\service-level grid around\\critical ratio};
\node[box,text width=19mm,right=6mm of P] (A) {\textbf{Joint plan set}\\$\mathcal A(s)=\mathcal A_F\times$\\$\mathcal A_P(s)\times\mathcal A_S(s)$};
\node[box,text width=27mm,right=6mm of A] (W) {\textbf{World model}\\demand model $\rightarrow$\\supply simulator\\(paths shared per price)};
\node[box,text width=22mm,above=of W] (R) {\textbf{North-star reward}\\fill, in-stock, sell-through,\\accuracy, capital, margin};
\node[box,text width=22mm,below=of W] (U) {\textbf{RL agent}\\$\pi(a\mid s)\propto e^{Q/\tau}$\\trust-gated};
\draw[arr] (F.east) -- (A); \draw[arr] (P) -- (A); \draw[arr] (S.east) -- (A);
\draw[arr] (A) -- (W); \draw[arr] (W) -- (R); \draw[arr] (W) -- (U);
\draw[arr] (R.east) -- ++(4mm,0) |- (U.east);
\node[box,text width=28mm,below=4mm of U] (O) {Published plan per function,\\with expected scores and risk};
\draw[arr] (U) -- (O);
\draw[arr,dashed] (O.west) -- node[below,pos=0.5]{realised outcomes recalibrate $b_i,s_i,\varepsilon_i$} ([xshift=-4mm]F.west |- O.west) -- ([xshift=-4mm]F.west) -- (F.west);
\end{tikzpicture}
\caption{Architecture. Each function keeps its own engine but publishes the set of options its science sanctions. The world model values every joint plan, and the RL agent returns a probability distribution over plans.}
\label{fig:arch}
\end{figure}

Each engine in Fig.~\ref{fig:arch} is a deployed standalone tool that now exposes the alternatives its own model considers credible.

\subsection{Forecast Agent}

\paragraph{Architecture.}
The base forecast follows the architecture of~\cite{ref_nlp}. Entity-embedded attributes and dense drivers feed multi-layer perceptron, recurrent and temporal-convolutional networks alongside boosted trees and random forests, combined by weighted K-best stacking~\cite{ref_wolpert}; history is cleaned of spikes and stock-out censoring.

\paragraph{Actions.}
From the stack's validation residuals, with bias $b_i$ and dispersion $\sigma_i$, the distribution-free Chebyshev--Cantelli inequality gives a credible interval $[\ell,u]$ valid for any error law with finite variance. Quantile rungs are placed inside it, and a bias-corrected offset is added:
\begin{equation}
\begin{aligned}
\ell_{i,t}&=\max(0,\hat y_{i,t}-\kappa\sigma_i),\quad u_{i,t}=\hat y_{i,t}+\kappa\sigma_i,\quad f^{(q)}_{i,t}=\ell_{i,t}+q(u_{i,t}-\ell_{i,t}),\\
o_{i,t}&=(1+b_i)\,\hat y_{i,t},\qquad\mathcal A_F=\{f^{(q)}:q\in\{0,0.1,\dots,1\}\}\cup\{o\}.
\end{aligned}
\label{eq:ladder}
\end{equation}
The offset removes a measured directional error rather than widening the interval. Crucially, the ladder is \emph{price-conditioned}: for price move $j$ every rung is built on $\hat y_{i,t}\,g_t(c_j)$, so a committed forecast always contains the price it will be sold at.

\subsection{Pricing and Markdown Agent}

\paragraph{Elasticity.}
Own-price elasticity blends an empirical estimate from historical price events with a machine-learned one, $\varepsilon_i=0.8\,\varepsilon^{\mathrm{emp}}_i+0.2\,\varepsilon^{\mathrm{ML}}_i$, clipped to $[-10,0]$. Empirical elasticity is unit lift over price change across historical price dips of at least $5\%$; series without evidence borrow from the hierarchy.

\paragraph{Actions.}
In season, prices only fall and stock is largely committed, so the pricing engine's options are markdown moves. From the style's current price, the set holds \emph{hold}, four further markdown steps taken now or deferred until after the holiday peak, and the two plans the business already runs:
\begin{equation}
\begin{aligned}
\mathcal A_P(s_i)=\{\text{hold}\}&\cup\bigl\{(\delta,\tau):\delta\in\{10,20,30,40\}\text{ pts},\ \tau\in\{\text{now},\text{post-peak}\}\bigr\}\\
&\cup\{\text{engine path},\ \text{cadence plan}\},
\end{aligned}
\label{eq:corridor}
\end{equation}
with depth capped at $70\%$ off list. The engine path is the markdown engine's daily recommendation and the cadence plan the business rule of Sect.~\ref{sec:exp}. Business rules restrict the set: no markdown before a style's first-markdown date in the merchandise calendar.

\subsection{Inventory Agent}
\label{sec:inv}

The supply engine orders when the inventory position \eqref{eq:inventory}, in days of cover, falls below lead time plus safety stock:
\begin{equation}
\text{if }IP_t<(L_i+SS_i^{(m)})\varphi_t:\;\;O_t=(L_i+R_i+SS_i^{(m)})\varphi_t-IP_t,\qquad SS^{(m)}_i=SS_i^{0}\,\frac{\Phi^{-1}(\alpha_m)}{\Phi^{-1}(0.95)},
\label{eq:reorder}
\end{equation}
where $\varphi_t$ is the committed forecast per day over the cover window and $SS^0_i$ the engine's $z\sigma\sqrt{L/\text{period}}$ buffer at $95\%$, converted to days and bounded to a business range. The right service level is the newsvendor critical ratio $\alpha^\star_i=c_u/(c_u+c_o)$, with $c_u$ the margin lost on a stock-out and $c_o$ the cost of carrying a unit over the cover window~\cite{ref_silver}. In our deployment, $\alpha^\star$ ranges from $0.44$ to $0.97$ (5th to 95th percentile, median $0.89$). Because $c_u,c_o$ are uncertain and the price move changes $c_u$, the agent chooses from a grid bracketing this range:
\begin{equation}
\mathcal A_S=\{\alpha\in\{0.80,0.85,0.90,0.95,0.975,0.99\}\},\qquad z_\alpha=\Phi^{-1}(\alpha)\in[0.84,2.33].
\label{eq:ssgrid}
\end{equation}
The committed forecast $f^{(k,j)}$ enters $\varphi_t$, which is how a forecast choice becomes a working-capital decision.

\section{North Stars and Trust Gating}
\label{sec:policy}

\begin{table}[t]
\caption{The six business scores, each in $[0,1]$ and computed per rollout over the horizon, and the weights $w$ of the four north stars used in the experiments.}\label{tab:ns}
\centering\scriptsize\setlength{\tabcolsep}{3.2pt}
\begin{tabular}{llcccc}
\toprule
Score $\phi_c$ & Definition & Balanced & Service & Capital & Margin\\
\midrule
Fill rate & $\sum_tS_t/\sum_tD_t$ & 1/6 & 0.35 & 0.10 & 0.10\\
In-stock & average over $t$ of $\min\bigl(1,(I_t+A_t)/D_t\bigr)$ & 1/6 & 0.35 & 0.05 & 0.10\\
Sell-through & $\sum_tS_t/(I_1+\sum_tA_t)$ & 1/6 & 0.05 & 0.30 & 0.10\\
Forecast accuracy & $1-\sum_t|f_t-D_t|/\sum_tD_t$ & 1/6 & 0.10 & 0.10 & 0.10\\
Working capital & $1-\overline{\kappa I}/\max_{a}\overline{\kappa I}$ (average stock at cost) & 1/6 & 0.05 & 0.35 & 0.10\\
Margin & $\sum_t\mathrm{GM}_t$ of \eqref{eq:margin}, min--max scaled across plans & 1/6 & 0.10 & 0.10 & 0.50\\
\bottomrule
\end{tabular}
\end{table}

\paragraph{North stars.}
A north star is one column of Table~\ref{tab:ns}: the business states what it values, and the same agent optimises it. Each plan's value uses \eqref{eq:obj} with $\alpha=0.2$, $\lambda=0.5$ and $\gamma=1$ over the planning horizon.

\paragraph{Trust gating.}
For series in the Critical, Low-trust or unmeasured forecast trust zones, the admissible set $\mathcal A(s)$ in \eqref{eq:policy} keeps only the central rungs $P_{30}$--$P_{70}$ and the offset, so the agent cannot take an extreme forecast position on demand it does not know.

\paragraph{Planning cycle.}
Per series, the agent (i)~builds the three action sets \eqref{eq:ladder}, \eqref{eq:corridor} and \eqref{eq:ssgrid}, (ii)~samples demand once per price move, (iii)~simulates supply for every admissible $(k,m)$ on those paths, and (iv)~publishes $\pi(\cdot\mid s_i)$, its conditionals \eqref{eq:chain} and the siloed alternative. A planner accepts or overrides it. In our deployment a style has up to $12\times11\times6=792$ joint plans \eqref{eq:joint}.

\section{Experiments}
\label{sec:exp}

\subsection{Deployment, Baselines and Protocol}

We evaluate on the e-commerce business of a specialty apparel retailer over its holiday peak and January clearance: eleven weekly planning periods from late November. We report no counts or volumes; every outcome is a ratio, index or percentage. The world model is built from the retailer's live inputs: a markdown snapshot with opening stock, list and current price, unit cost, elasticity and the markdown engine's daily recommended path; the daily neural forecast with its measured accuracy and trust zone; the merchandise calendar giving each flow's set date, first-markdown date and exit week; and the daily calendar of sitewide coupons ($31\%$ off in the first week, falling to $0$--$20\%$ in January), which stack on any markdown.

\paragraph{Baselines from the business.}
\emph{Business cadence} is the retailer's rule-based plan, built from its merchandise calendar: full price until the flow's first-markdown date, $30\%$ off at that date, ten further points every four weeks, $60\%$ at the flow's exit week, capped at $70\%$; the forecast is committed at $P_{50}$ and replenishment runs at $95\%$ service. \emph{Siloed}, the product policy \eqref{eq:silo}, executes the markdown engine's own path, commits the forecast rung most accurate at the current price, and replenishes at $95\%$. \emph{Hand-off} tells the forecast the engine's prices first.

\paragraph{Protocol.}
Replenishment \eqref{eq:reorder} in season is a transfer of stock from the store network to the web, which the retailer's promotional calendar shows it already uses; we assume a one-week lead time, a transferable pool of half the opening web stock and a handling cost of $10\%$ of unit cost. Stock of flows exiting within the horizon is cleared at half its cost, holding costs $25\%$ a year, and with no locked-forecast history the bias $b$ is zero, so the offset is the point forecast. Plans are \emph{chosen} on 100 simulated demand scenarios and \emph{scored} on 100 fresh ones. Outcomes are simulated from live inputs; the accuracies below are realised.

Realised forecast accuracy is measured for $87\%$ of stocked styles: median WMAPE is $0.73$ and for $37\%$ the error exceeds demand~\cite{ref_morlidge}, so the world model draws demand with each style's own error.

\subsection{What the Data Show}

\begin{table}[t]
\caption{Evidence from the deployment's live data: the merchandise calendar, markdown snapshot, forecast, and daily promotion and site-traffic history. Shares are of stocked styles unless stated.}\label{tab:evidence}
\centering\scriptsize\setlength{\tabcolsep}{3pt}
\begin{tabular}{p{2.3cm}p{7.0cm}r}
\toprule
Functions & Insight & Value\\
\midrule
Price vs stock & Styles the engine marks down further in the next three weeks & $60\%$\\
 & Styles holding less stock than their 11-week forecast / more than twice it & $55\%$ / $27\%$\\
Price vs rules & Engine and calendar cadence differ by $>10$ points of depth (cadence deeper / engine deeper) & $60\%$ ($44$ / $16$)\\
 & Styles past their first-markdown date still at full price & $20\%$\\
 & Styles launched in the last 90 days already marked down & $51\%$\\
Stock vs calendar & Stock at cost in flows past their exit week / exiting within the window & $10\%$ / $13\%$\\
Price vs promotions & Days with a sitewide coupon: whole year / holiday window & $53\%$ / $70\%$\\
 & Holiday coupon depth repeating last year's on the same day & $90\%$\\
 & Orders on coupon days vs other days (all coupons / $\ge30\%$ off) & $1.55\times$ / $2.56\times$\\
Price vs demand & Stock at cost on price-inelastic styles ($|\varepsilon|<1$), where cuts lose revenue & $8\%$\\
\bottomrule
\end{tabular}
\end{table}

Table~\ref{tab:evidence} shows each silo seeing only part of the picture: the engine and the calendar rule discount styles that are already short, while a fifth of styles due for markdown sit at full price and a tenth of stock value sits in flows past exit. Sitewide coupons run on most holiday days, repeat last year's calendar and lift orders by half (two-and-a-half times at $30\%$ off or more), yet ignore each style's stock and markdown; the world model treats them as part of the environment.

\subsection{Business Scorecard}

\begin{table}[t]
\caption{Scorecard on held-out scenarios. Indices are relative to the siloed engine plan ($=100$); GMROI is margin per unit of average inventory at cost.}\label{tab:main}
\centering\scriptsize\setlength{\tabcolsep}{2.6pt}
\begin{tabular}{lcccccccc}
\toprule
Policy & Fill (\%) & In-stock (\%) & Sell-thr.\ (\%) & WMAPE & Inventory & Margin & Revenue & GMROI\\
\midrule
Business cadence & 57.0 & 59.8 & 70.7 & 0.537 & 108.8 & 110.5 & 103.0 & 102\\
Siloed (engine) & 64.0 & 61.0 & 73.6 & 0.515 & 100.0 & 100.0 & 100.0 & 100\\
Hand-off & 65.7 & 61.8 & 73.8 & \textbf{0.443} & 101.4 & 101.9 & 102.4 & 101\\
\midrule
Joint, Balanced & \textbf{69.7} & 67.3 & 67.8 & 0.458 & 112.0 & 148.0 & \textbf{118.1} & \textbf{132}\\
Joint, Service & 69.3 & \textbf{68.1} & 64.9 & 0.459 & 117.1 & \textbf{152.7} & 117.8 & 130\\
Joint, Capital & 62.7 & 60.9 & \textbf{74.1} & 0.470 & \textbf{98.7} & 102.5 & 102.5 & 104\\
Joint, Margin & 69.0 & 67.9 & 64.9 & 0.473 & 116.8 & \textbf{152.7} & 118.0 & 131\\
\bottomrule
\end{tabular}
\end{table}

\begin{figure}[t]
\centering
\begin{tikzpicture}
\begin{axis}[width=0.52\textwidth,height=4.1cm,xlabel={\scriptsize Average inventory (index)},ylabel={\scriptsize Margin (index)},
 xmin=94,xmax=122,ymin=92,ymax=160,tick label style={font=\tiny},label style={font=\scriptsize},
 nodes near coords,point meta=explicit symbolic,every node near coord/.append style={font=\tiny,anchor=south west,inner sep=1pt}]
\addplot[only marks,mark=square*,mark size=1.6pt,gray] coordinates {(100,100)[Siloed] (101.4,101.9)[] (108.8,110.5)[Cadence]};
\addplot[only marks,mark=*,mark size=2pt,black] coordinates {(112.0,148.0)[Bal.] (117.1,152.7)[Serv.] (98.7,102.5)[Cap.] (116.8,152.7)[]};
\end{axis}
\end{tikzpicture}\hfill
\begin{tikzpicture}
\begin{axis}[width=0.5\textwidth,height=4.1cm,ybar,bar width=5pt,ymin=0.5,ymax=0.82,
 symbolic x coords={Balanced,Service,Capital,Margin},xtick=data,tick label style={font=\tiny},
 ylabel={\scriptsize North-star reward},label style={font=\scriptsize},
 legend style={font=\tiny,at={(0.5,1.02)},anchor=south,draw=none,fill=none,legend columns=2},legend cell align=left]
\addplot[fill=gray!40,nodes near coords,every node near coord/.append style={font=\tiny,rotate=90,anchor=west}] coordinates {(Balanced,0.610) (Service,0.643) (Capital,0.596) (Margin,0.644)};
\addplot[fill=black,nodes near coords,every node near coord/.append style={font=\tiny,rotate=90,anchor=west}] coordinates {(Balanced,0.645) (Service,0.684) (Capital,0.610) (Margin,0.767)};
\legend{Best baseline,Joint agent}
\end{axis}
\end{tikzpicture}
\caption{Left: margin vs inventory, joint plans (circles) against baselines (squares; unlabelled: Hand-off, Joint Margin). Right: held-out reward, joint agent vs best baseline (Siloed: $0.603$, $0.635$, $0.594$, $0.639$).}
\label{fig:frontier}
\end{figure}
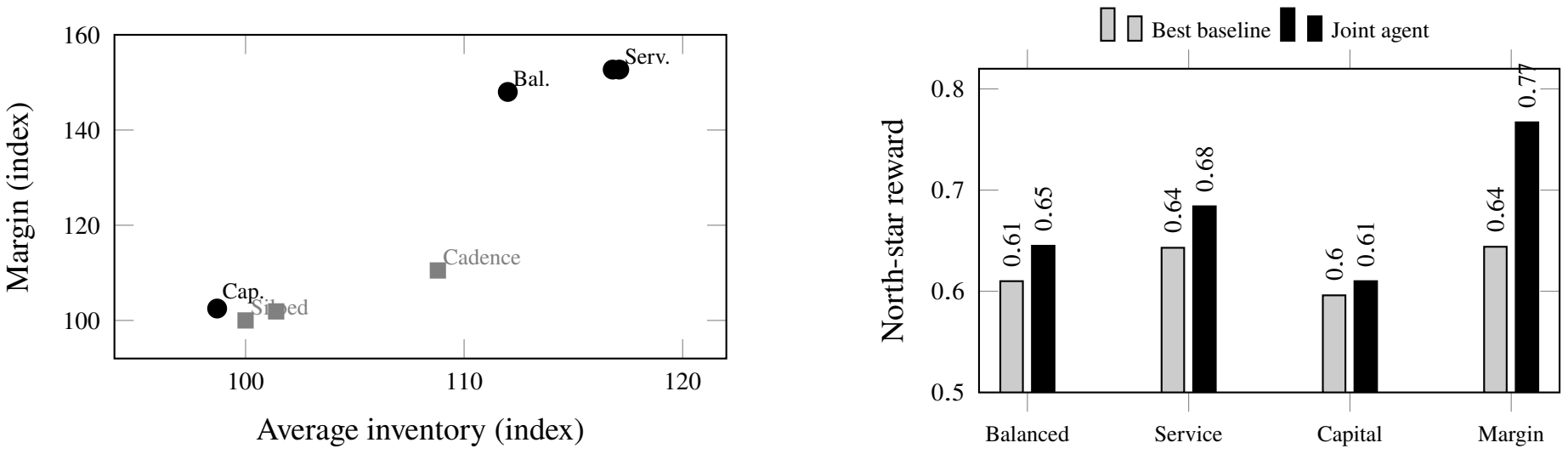

Table~\ref{tab:main} and Fig.~\ref{fig:frontier} give the headline: the value of coordination \eqref{eq:voc} is positive on every north star: the joint agent earns the highest reward on unseen scenarios, from $2\%$ (capital) to $19\%$ (margin) above the best baseline. Its plan scores at least as well as the engine's on $74\%$ of styles and as the business cadence on $99\%$.

\paragraph{More margin from the same stock.}
With the balanced objective, margin is $48\%$ above the engine plan and revenue $18\%$ above it, fill rises from $64\%$ to $70\%$ and in-stock from $61\%$ to $67\%$. The cost is $12\%$ more average inventory and six points less sell-through, as the agent stops discounting units that would sell anyway; GMROI still rises by a third.

\paragraph{The north star is a dial.}
The capital-first agent holds inventory at the engine's level with the highest sell-through and $2.5\%$ more margin; service- and margin-first agents carry more stock for the highest in-stock and margin.

\paragraph{Rules and information sharing are not coordination.}
The calendar cadence ignores stock: $10\%$ more margin than the engine but the lowest fill and most inventory. Hand-off gives the best accuracy yet moves margin under $2\%$.

\subsection{What the Agent Learned}

\begin{table}[t]
\caption{Volume-weighted mix of chosen actions (\%); depth is the average discount off list (current $29.6\%$, cadence $51.0\%$).}\label{tab:mix}
\centering\scriptsize\setlength{\tabcolsep}{3.0pt}
\begin{tabular}{llccccc}
\toprule
Lever & Choice & Siloed & Balanced & Service & Capital & Margin\\
\midrule
Forecast & Rungs $\le P_{30}$ / $P_{40}$--$P_{60}$ / $\ge P_{70}$ & 21 / 72 / 0 & 22 / 69 / 0 & 20 / 66 / 0 & 42 / 49 / 0 & 30 / 60 / 0\\
 & Point forecast $o$ & 7 & 9 & 13 & 9 & 10\\
\midrule
Price & Hold / markdown now / after peak & 0 / 0 / 0 & 66 / 32 / 1 & 78 / 20 / 1 & 29 / 62 / 1 & 74 / 24 / 3\\
 & Engine path / cadence plan & 100 / 0 & 1 / 0 & 0 / 0 & 7 / 2 & 0 / 0\\
 & Average depth off list & 44.3 & 34.7 & 32.2 & 47.5 & 32.4\\
\midrule
Replenishment & Service $\le85\%$ / $90$--$95\%$ / $\ge97.5\%$ & 0 / 100 / 0 & 61 / 7 / 32 & 60 / 6 / 35 & 75 / 14 / 11 & 62 / 5 / 33\\
\bottomrule
\end{tabular}
\end{table}

Given no rules beyond the calendar, the agent's choices (Table~\ref{tab:mix}) read like a merchandiser's playbook.

\paragraph{Price follows stock.}
On styles holding less than four weeks of forecast demand, the agent holds price $90\%$ of the time: those units will sell out, and a markdown only gives margin away. On styles holding more than twice their horizon forecast, it marks down immediately $61\%$ of the time. Part of the fill gain reflects not stimulating demand that cannot be served; revenue, not flattered this way, still rises $18\%$.

\paragraph{Replenishment is polarised.}
Instead of a uniform $95\%$, the balanced agent requests transfers at $97.5$--$99\%$ service for a third of volume, where full-price stock-outs are costly, and at $80$--$85\%$ for most of the rest.

\subsection{A Worked Decision}

Consider a high-volume style already $58\%$ off list, with elasticity $-1.45$, forecast error $0.52$ and about four weeks of stock. The engine takes it to $63\%$, then $70\%$ off in the coupon-heavy holiday weeks, and the price response \eqref{eq:price} lifts demand accordingly; the extra demand cannot be served (fill $0.48$) and each unit earns little.

The world model sees that the stock will clear at the current price. The top three plans all \emph{hold} the price, commit $P_{40}$ of demand at that price, and differ only in replenishment service ($80$, $85$ or $90\%$; $\pi=0.15$, $0.12$, $0.11$). Fill rises to $0.67$, accuracy from $0.51$ to $0.59$, margin roughly doubles and $\widehat Q_w$ rises from $0.56$ to $0.72$: the price decision is clear-cut, the buffer a matter of taste, the conditional structure of \eqref{eq:chain}.

\subsection{Where the Value Comes From, and Robustness}

Optimising one lever at a time with the others at their siloed defaults (balanced reward; siloed $0.603$), the forecast commitment alone reaches $0.611$, replenishment alone $0.612$ and markdown alone $0.647$; all three reach $0.649$, and trust gating costs $0.004$. In season the markdown dominates, and its value comes from choosing it against the stock position, which the pricing silo ignores.

\paragraph{Misspecified world model.}
We re-scored the chosen plans, without re-optimising, in four deliberately wrong worlds: elasticities halved or raised by half, and demand $20\%$ below or above forecast. In every world the joint agent's balanced reward ($0.604$--$0.670$) stays above the engine's ($0.577$--$0.619$) and the cadence's ($0.522$--$0.572$).

\section{Conclusion}

Merchandising needs one decision-maker that sees the forecast, pricing and supply alternatives together. A reinforcement-learning agent planning in a world model built from the existing engines provides it, and siloed planning becomes the restricted policy \eqref{eq:silo}. On a live apparel deployment the agent beat the retailer's markdown engine and its calendar cadence on every north star (Table~\ref{tab:main}), holding price where stock would sell and marking down where it was long, and kept its advantage under a deliberately wrong world model. Shadow mode and a controlled pilot are next.

\end{document}